\documentclass{article}

\usepackage{microtype}
\usepackage{graphicx}
\graphicspath{{figures/}}
\usepackage{subcaption}
\usepackage{booktabs}
\usepackage{xcolor}
\usepackage{xurl}
\usepackage{hyperref}

\usepackage[preprint]{icml2027}
\hypersetup{pdfsubject={Preprint}}

\usepackage{amsmath}
\usepackage{amsthm}
\usepackage{amssymb}
\usepackage{placeins}

\newcommand{\smallscale}{\mbox{0.4B-A0.1B}}
\newcommand{\midscale}{\mbox{1.4B-A0.3B}}
\newcommand{\largescale}{\mbox{2.5B-A0.5B}}

\icmltitlerunning{Spectral Control for LatentMoE}

\begin{document}

\twocolumn[
\icmltitle{Spectral Control for LatentMoE}

\begin{icmlauthorlist}
\icmlauthor{Danyal Ahmed}{sorbonne}
\icmlauthor{John Zarka}{sorbonne}
\icmlauthor{Paul Janson}{concordia,mila}
\icmlauthor{Eugene Belilovsky}{concordia,mila}
\icmlauthor{Edouard Oyallon}{sorbonne,cnrs}
\end{icmlauthorlist}

\icmlaffiliation{sorbonne}{
Sorbonne University, Paris, France }

\icmlaffiliation{concordia}{
Concordia University, Montreal, Canada }

\icmlaffiliation{mila}{
Mila -- Quebec AI Institute, Montreal, Canada }

\icmlaffiliation{cnrs}{
CNRS, Paris, France }

\icmlcorrespondingauthor{Danyal Ahmed}{
danyal.ahmed@sorbonne-universite.fr }

\vskip 0.3in
]

\printAffiliationsAndNotice{}

\begin{abstract}
Mixture-of-Experts (MoE) architectures increase model capacity while activating only a subset of parameters for each token. LatentMoE revisits this design by moving expert computation and communication to a lower-dimensional latent space, but its factorized expert path can become unstable at large scale. We observe that LatentMoE's effective expert weights are low-rank matrix products with factors shared across experts. This connects LatentMoE to low-rank pretraining of dense Transformers, where Spectron~\citep{janson2026spectron} stabilizes training by controlling the spectral norm of updates to the effective weight matrices through learning-rate adaptation. This motivates a natural extension of Spectron to LatentMoE that accounts for the sharing of factors across experts. Across the three model scales, our extension reduces held-out validation perplexity relative to Muon by $1.4\%$, $1.5\%$, and $1.3\%$ at \smallscale{}, \midscale{}, and \largescale{}, respectively. In elevated-learning-rate stress tests, Muon's loss spikes coincide with growing effective expert-update norms and internal activations, while Spectron better controls both quantities and exhibits no loss spikes of comparable magnitude over the same interval, suggesting greater robustness to learning-rate selection. Compared to Muon with Kimi K3's architectural stabilizers, Spectron achieves competitive perplexity at the scales considered without requiring modifications to the forward computation.
\end{abstract}

\section{Introduction}

As large language models (LLMs) scale, increasing model capacity with dense architectures also increases the computation required per token, limiting the deployment of larger models under a fixed inference budget. Mixture-of-Experts (MoE) models partially decouple these quantities by replacing dense feed-forward layers with multiple experts and activating only a subset for each token~\citep{shazeer2017outrageously}. MoE layers have consequently become increasingly common in leading LLMs~\citep{comanici2025gemini25pushingfrontier,openai2025gptoss120bgptoss20bmodel,yang2025qwen3technicalreport}. Recent scaling-law studies further suggest that MoEs become increasingly compute-efficient relative to dense models as model scale and training FLOP budget increase~\citep{krajewski2024scalinglawsfinegrainedmixture,tian2025greaterleveragescalinglaws}. However, FLOPs alone do not capture the practical cost of MoEs: large expert pools increase memory requirements, while expert parallelism adds to the communication overhead of distributed training~\citep{zarka2026breaking,kopyshevskiy2026lacco,nabli2026acco}. LatentMoE~\citep{elango2026latentmoe} revisits MoE design to improve accuracy per FLOP and parameter by moving expert computation and communication to a lower-dimensional latent space.

At large scale, \citet{kimi2026k3} report severe training instabilities in LatentMoE's factorized expert path, including exploding internal activations, and introduce architectural modifications to address them. Separately, earlier work has documented poor training dynamics and instabilities when training models with low-rank factorized weights and proposed several approaches to mitigate these issues~\citep{wang2021pufferfish,khodak2021initialization,wei2024building}. Spectron~\citep{janson2026spectron}, in particular, adapts Muon~\citep{jordan2024muon} to control the updates induced on effective weight matrices during low-rank pretraining of dense Transformers. We observe that the effective expert matrices in LatentMoE can be written as two-factor products of the same form studied in this prior work, but with one of the factors shared across experts. Building on this structural connection, we extend Spectron to the shared factorization of LatentMoE and investigate whether its benefits carry over to this setting.

We test Spectron at three full-rank MoE reference scales, denoted by total and active parameter counts: \smallscale{}, \midscale{}, and \largescale{}. The Joint MoE scaling-law formula~\citep{ludziejewski2025joint} sets the model--token allocation for each reference, and the corresponding LatentMoE models use the same training-compute budgets. Spectron lowers validation perplexity by more than $1\%$ at all three scales relative to Muon on the same LatentMoE architecture. To probe stability, we follow prior work showing that elevated learning rates can reproduce large-scale instabilities in smaller models~\citep{wortsman2024smallscale} and apply equal multipliers to each method's tuned rates. Muon's loss spikes coincide with growing effective expert-update norms and internal activations, whereas Spectron controls both and shows no analogous spikes over the observed interval. We also compare against Muon with Kimi K3's architectural stabilizers and find Spectron competitive across the scales considered.

\paragraph{Contributions.} We make the following contributions. \textbf{(1)} We extend Spectron to LatentMoE's shared low-rank factorization by adapting its learning-rate rules to account for shared factors. To our knowledge, this is the first optimizer-level stabilization method designed specifically for LatentMoE. \textbf{(2)} We show that, under matched training compute, Spectron reduces validation perplexity by more than $1\%$ relative to Muon at all three scales. \textbf{(3)} We use elevated-learning-rate stress tests to show that Muon's loss spikes coincide with growing effective expert-update norms and internal activations, while Spectron better controls both quantities and exhibits no loss spikes of comparable magnitude. \textbf{(4)} We compare optimizer-level and architectural stabilization, showing that Spectron achieves competitive perplexity relative to Muon with Kimi K3's architectural stabilizers without modifying the forward computation.

\paragraph{Structure of the paper.} Sec.~\ref{sec:spectron-latentmoe} introduces our adaptation of Spectron to the shared factorization used by LatentMoE. Sec.~\ref{sec:experiments} presents our experimental setup, main scaling results, learning-rate stress tests, and comparison with the Kimi K3 architectural stabilizers. Additional architecture, optimization, and compute-accounting details are provided in Appendix~\ref{app:experimental-details}.

\section{Related Work}

\paragraph{Low-Rank Parameterization and Pretraining.} Low-rank representations have been explored for efficient model adaptation and distributed training~\citep{hu2022lora,janson2026learned}. LoRA, for example, freezes pretrained full-rank weights and learns low-rank residual updates. However, training models whose weights are factorized from initialization can exhibit poor training dynamics and degraded performance~\citep{wang2021pufferfish,khodak2021initialization,wei2024building}. \citet{khodak2021initialization} improve factorized training through spectral initialization and Frobenius decay. Pufferfish~\citep{wang2021pufferfish} begins training with a full-rank model, then switches to a low-rank parameterization initialized via truncated SVD for the remainder of training. For dense Transformer language models, \citet{wei2024building} introduce Self-Guided Training, which uses an auxiliary dense residual branch to guide low-rank feed-forward layers during early training before gradually reducing the dense contribution to zero. Spectron~\citep{janson2026spectron} instead enables low-rank pretraining through an optimizer adapted to the factorized parameterization. In LatentMoE, shared latent projections form part of the expert computation itself, inducing low-rank effective expert matrices.

\paragraph{Latent Mixture-of-Experts.} LatentMoE~\citep{elango2026latentmoe} computes routing decisions from the original hidden representation and then projects each token to a lower-dimensional latent space where expert computation and expert-parallel communication are performed. The weighted expert outputs are subsequently aggregated and projected back to the model dimension. This reduces expert FLOPs, parameter memory, and communication volume. In the $\ell\text{-MoE}_{\mathrm{acc}}$ configuration of \citet{elango2026latentmoe}, these savings are reinvested by increasing both the number of experts and the routing top-$k$. The authors recommend this configuration for Pareto-optimal accuracy versus inference cost and we adopt it in our experiments.  The original work evaluates LatentMoE pretraining at scales up to $95$B total and $8$B active parameters. The architecture was later scaled to $550$B total and $55$B active parameters in Nemotron 3 Ultra~\citep{nvidia_nemotron_3_ultra_2026}. \citet{kimi2026k3} further scale LatentMoE to $2.8$T total and $104$B active parameters. They report that the multi-stage composition of the latent down-projection, gated expert FFN, and shared up-projection is ill-conditioned, leading to exploding internal activations. To mitigate this instability, they add an RMSNorm before the shared latent up-projection and replace SwiGLU with the bounded SiTU-GLU activation.

\paragraph{Spectral and Orthogonalized Optimization.} Muon~\citep{jordan2024muon} approximately orthogonalizes matrix-valued update directions, flattening their singular values and controlling the spectral norm of the update. This can be interpreted as taking a step within a spectral norm constraint~\citep{pethick2025lmo}. However, applying Muon independently to the factors of a low-rank matrix does not directly control the update induced on their product. Spectron~\citep{janson2026spectron} extends spectral control to factorized weights by using a factor learning rate determined jointly by the spectral norms of both factors, thereby controlling the update induced on the effective weight matrix. We review the construction in Sec.~\ref{subsec:spectron-AB}. Empirically, the original study finds that Spectron better controls effective-weight update norms and activation RMS changes than low-rank AdamW or Muon and reports improved validation perplexity across the scales studied. We extend this spectral control to LatentMoE, where the effective expert matrices have the same two-factor form but share latent up- and down-projections across experts.

\paragraph{Training Stability and Learning-Rate Stress Tests.} Reproducing the training instabilities reported by \citet{kimi2026k3} at their model scale is computationally expensive. However, \citet{wortsman2024smallscale} show that certain instabilities observed in large Transformers can be reproduced in smaller models by increasing the learning rate, motivating its use as a small-scale stress test for training stability. \citet{janson2026spectron} also evaluate learning-rate sensitivity in native low-rank pretraining and report stable training at learning rates where low-rank baselines develop loss spikes. More recently, \citet{qwen2026design} adopt a similar methodology to validate the Qwen3.8-Next MoE training recipe. Motivated by this line of work, we evaluate Muon and Spectron on LatentMoE above their tuned learning rates to probe differences in optimizer robustness that may not become apparent at our training scales.

\section{Spectron for LatentMoE}
\label{sec:spectron-latentmoe}

\subsection{LatentMoE as a Shared Factorization}

\begin{figure*}[!t]
    \centering
    \includegraphics[width=0.75\textwidth]{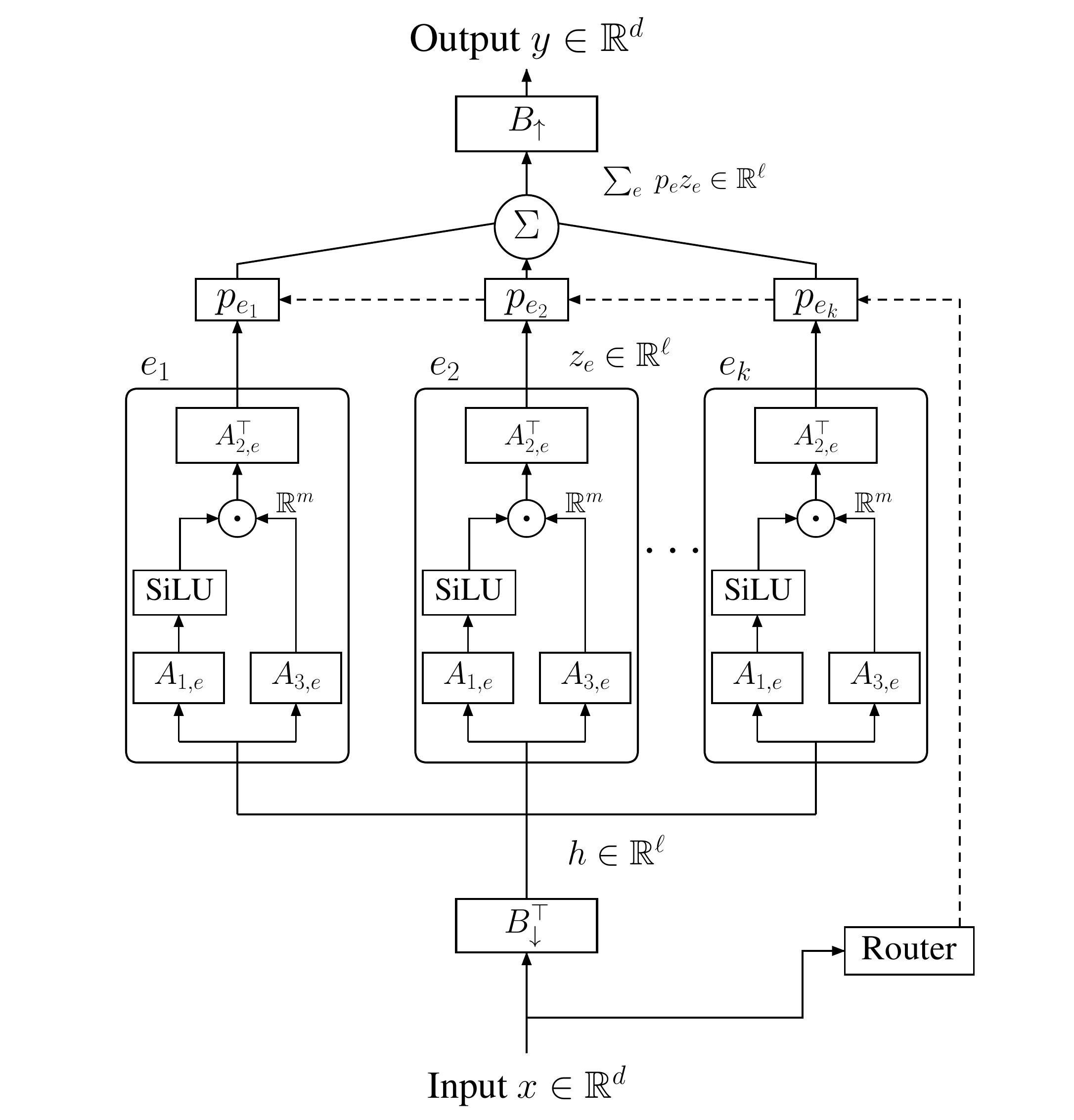}
    \caption{\textbf{LatentMoE architecture.}
    The shared projections $B_{\downarrow}^{\top}$ and $B_{\uparrow}$
    map between the model and latent spaces. Selected SwiGLU experts
    operate in the latent space, and their outputs are aggregated
    using router weights before the shared up-projection.}
    \label{fig:spectron-diagram}
\end{figure*}

LatentMoE~\citep{elango2026latentmoe} moves expert computation and communication to a lower-dimensional latent space as illustrated in Fig.~\ref{fig:spectron-diagram}. Let $x\in\mathbb{R}^{d}$ denote the input token representation, $d$ the model dimension, $m$ the expert intermediate dimension, and $\ell<d$ the latent dimension. LatentMoE introduces a shared down-projection $B_{\downarrow}^{\top}\in\mathbb{R}^{\ell\times d}$ and a shared up-projection $B_{\uparrow}\in\mathbb{R}^{d\times\ell}$. For $E$ experts, let $A_{1,e},A_{3,e},A_{2,e}\in\mathbb{R}^{m\times\ell}$ denote the expert matrices for expert $e$.

The input is first projected down to the latent space,
\begin{equation}
    h = B_{\downarrow}^{\top}x \in \mathbb{R}^{\ell}.
\end{equation}
For each selected expert $e$, the gated feed-forward network (FFN) produces
\begin{equation}
    z_e
    =
    A_{2,e}^{\top}
    \left[
        \phi(A_{1,e}h)
        \odot
        A_{3,e}h
    \right]
    \in\mathbb{R}^{\ell},
\end{equation}
where $\phi$ denotes SiLU in the SwiGLU baseline. The selected expert outputs are aggregated in the latent space and then projected back up to the model dimension,
\begin{equation}
    \operatorname{FFN}_{\mathrm{LatentMoE}}(x)
    =
    B_{\uparrow}
    \sum_{e\in\mathcal{T}(x)}
    p_e(x)z_e
    \in \mathbb{R}^{d},
    \label{eq:latentmoe-ffn}
\end{equation}
where $\mathcal{T}(x)$ is the set of selected experts and $p_e(x)$ are their routing weights.

Substituting the latent representation and expert output into Eq.~\eqref{eq:latentmoe-ffn} gives
\begin{equation}
\begin{aligned}
&\operatorname{FFN}_{\mathrm{LatentMoE}}(x) =\\
&\sum_{e\in\mathcal{T}(x)}
p_e(x)\,B_{\uparrow}A_{2,e}^{\top}
\left[
\phi(A_{1,e}B_{\downarrow}^{\top}x)
\odot A_{3,e}B_{\downarrow}^{\top}x
\right].
\end{aligned}
\label{eq:latentmoe-composed}
\end{equation}
The three effective expert matrices in the original model space are therefore
\begin{equation}
\begin{aligned}
    \widetilde W_{1,e}
        &=A_{1,e}B_{\downarrow}^{\top},\\
    \widetilde W_{3,e}
        &=A_{3,e}B_{\downarrow}^{\top},\\
    \widetilde W_{2,e}
        &=B_{\uparrow}A_{2,e}^{\top}.
\end{aligned}
\label{eq:latent-effective-weights}
\end{equation}
Each effective matrix is a two-factor product with inner dimension $\ell$, and hence has rank at most $\ell$. Following \citet{elango2026latentmoe}, we set $\ell=d/4$ in our experiments.

The factorization in Eq.~\eqref{eq:latent-effective-weights} is coupled across experts. $B_{\downarrow}$ is shared by $\widetilde W_{1,e}$ and $\widetilde W_{3,e}$ for all experts, while $B_{\uparrow}$ is shared by every $\widetilde W_{2,e}$. A single update to either projection therefore affects multiple effective expert matrices. This shared structure leads to a principled adaptation of Spectron which we derive after first reviewing the original two-factor setting.

\subsection{Spectron in the Standard Two-Factor Setting}
\label{subsec:spectron-AB}

Consider a weight matrix $W\in\mathbb{R}^{d_{\mathrm{out}}\times d_{\mathrm{in}}}$ parameterized as
\begin{equation}
    W=AB^\top,
    \qquad
    A\in\mathbb{R}^{d_{\mathrm{out}}\times r},
    \quad
    B\in\mathbb{R}^{d_{\mathrm{in}}\times r}.
    \label{eq:spectron-factorization}
\end{equation}
An update to the two factors induces the composite weight update
\begin{equation}
    \Delta W
    =
    \Delta A B^\top
    + A\Delta B^\top
    + \Delta A\Delta B^\top.
    \label{eq:spectron-composite-update}
\end{equation}

Spectron~\citep{janson2026spectron} controls the factor updates so that the spectral norm of the resulting composite update remains bounded by the learning rate. Specifically, it targets
\begin{equation}
    \|\Delta W\|_2\leq\eta,
    \label{eq:spectron-target}
\end{equation}
where $\eta$ determines the scale of the effective-weight update.

Consider factor updates satisfying
\begin{equation}
    \|\Delta A\|_2\leq\rho,
    \qquad
    \|\Delta B\|_2\leq\rho,
    \label{eq:spectron-factor-bound}
\end{equation}
where $\rho$ is the factor learning rate to be determined. Applying the triangle inequality and submultiplicativity of the spectral norm to Eq.~\eqref{eq:spectron-composite-update} gives
\begin{align}
    \|\Delta W\|_2
    &\leq
    \|\Delta A\|_2
    \left(\|B\|_2+\|\Delta B\|_2\right)
    +
    \|A\|_2\|\Delta B\|_2
    \nonumber\\
    &\leq
    \rho\left(\|A\|_2+\|B\|_2\right)+\rho^2.
    \label{eq:spectron-composite-bound}
\end{align}
For $\rho\leq1$,
\begin{equation}
    \|\Delta W\|_2
    \leq
    \rho
    \left(
        \|A\|_2+\|B\|_2+1
    \right).
    \label{eq:spectron-bound}
\end{equation}
Spectron therefore sets
\begin{equation}
    \rho(A,B;\eta)
    =
    \frac{\eta}
    {\|A\|_2+\|B\|_2+1},
    \label{eq:spectron-radius}
\end{equation}
which yields the desired bound $\|\Delta W\|_2\leq\eta$ in this regime. Thus, each factor's learning rate depends on the spectral norms of both factors in the product rather than on that factor alone.

In practice, Spectron estimates the factor spectral norms with power iteration and applies the resulting scale to Muon-orthogonalized update directions. For the LatentMoE feed-forward path, we denote the effective-weight learning rate $\eta$ by $\eta_{\mathrm{ffn}}$.

\subsection{Deriving Shared-Factor Learning Rates}

We now derive the Spectron factor learning rates for the shared projections in Eq.~\eqref{eq:latent-effective-weights}, which participate in multiple effective expert matrices. If each effective matrix were considered separately, Eq.~\eqref{eq:spectron-radius} would give
\begin{align}
    \rho_{1,e}
    &=
    \frac{\eta_{\mathrm{ffn}}}
    {
        \|A_{1,e}\|_2
        +
        \|B_{\downarrow}\|_2
        +1
    },
    \\
    \rho_{3,e}
    &=
    \frac{\eta_{\mathrm{ffn}}}
    {
        \|A_{3,e}\|_2
        +
        \|B_{\downarrow}\|_2
        +1
    },
    \\
    \rho_{2,e}
    &=
    \frac{\eta_{\mathrm{ffn}}}
    {
        \|B_{\uparrow}\|_2
        +
        \|A_{2,e}\|_2
        +1
    }.
    \label{eq:latent-pairwise-radii}
\end{align}
The expert-specific factors $A_{1,e}$, $A_{3,e}$, and $A_{2,e}$ each participate in a single effective matrix and can therefore use their corresponding factor learning rates directly. Each shared projection, however, requires a single factor learning rate that satisfies the constraints for all effective matrices in which it participates.

Consider first $B_{\uparrow}$. To enforce the pairwise Spectron bounds for every expert $e$ on $\widetilde W_{2,e}=B_{\uparrow}A_{2,e}^{\top}$, we impose
\begin{equation}
    \|\Delta B_{\uparrow}\|_2
    \leq
    \rho_{2,e},
    \qquad \forall e.
    \label{eq:shared-up-constraints}
\end{equation}
The largest factor learning rate satisfying all of these inequalities is therefore
\begin{align}
    \rho_{\uparrow}
    &=
    \min_e \rho_{2,e}
    \nonumber\\
    &=
    \min_e
    \frac{\eta_{\mathrm{ffn}}}
    {
        \|B_{\uparrow}\|_2
        +
        \|A_{2,e}\|_2
        +1
    }
    \nonumber\\
    &=
    \frac{\eta_{\mathrm{ffn}}}
    {
        \|B_{\uparrow}\|_2
        +
        \max_e\|A_{2,e}\|_2
        +1
    }.
    \label{eq:shared-up-radius}
\end{align}

The shared down-projection participates in two effective matrices for every expert. To enforce the pairwise Spectron bounds for both effective matrices of every expert, we impose
\begin{equation}
    \|\Delta B_{\downarrow}\|_2
    \leq
    \rho_{1,e},
    \qquad
    \|\Delta B_{\downarrow}\|_2
    \leq
    \rho_{3,e},
    \qquad
    \forall e.
    \label{eq:shared-down-constraints}
\end{equation}
The largest factor learning rate satisfying all of these constraints is
\begin{align}
    \rho_{\downarrow}
    &=
    \min_{e,\;j\in\{1,3\}}
    \rho_{j,e}
    \nonumber\\
    &=
    \frac{\eta_{\mathrm{ffn}}}
    {
        \|B_{\downarrow}\|_2
        +
        \max_e
        \left\{
            \|A_{1,e}\|_2,
            \|A_{3,e}\|_2
        \right\}
        +1
    }.
    \label{eq:shared-down-radius}
\end{align}
Thus, the maximum partner norm in the denominator follows directly from requiring a single shared-factor learning rate to satisfy every pairwise constraint simultaneously.

By construction, $\rho_{\downarrow}\leq\rho_{1,e},\rho_{3,e}$ and $\rho_{\uparrow}\leq\rho_{2,e}$ for every expert $e$. When the actual factor updates satisfy their prescribed spectral-norm bounds, these learning rates enforce the pairwise Spectron constraints, ensuring $\|\Delta\widetilde W_{j,e}\|_2\leq\eta_{\mathrm{ffn}}$ for all $j\in\{1,2,3\}$ and all experts, provided $\rho_{j,e}\leq1$. This extends Spectron's effective-weight control to the shared low-rank factorization of LatentMoE.

\section{Experiments}
\label{sec:experiments}

\subsection{Experimental Setup}
\label{sec:experimental-setup}

\paragraph{Models and comparisons.} We consider three reference scales defined by full-rank MoEs at \smallscale{}, \midscale{}, and \largescale{}. The full-rank Qwen3-style MoE~\citep{yang2025qwen3technicalreport} uses $64$ experts with top-$8$ routing. For LatentMoE~\citep{elango2026latentmoe}, we follow the recommended $\ell\text{-MoE}_{\mathrm{acc}}$ configuration with latent width $\ell=d/4$. This reduces the expert input dimension by a factor of four and increases both the number of experts and the routing top-$k$ by the same factor, giving $256$ experts with top-$32$ routing. On this fixed LatentMoE architecture, we compare Muon with our adapted Spectron optimizer.

Table~\ref{tab:experiment-summary} summarizes the model sizes and training horizons at the three reference scales.

\begin{table}[t]
    \centering
    \small
    \setlength{\tabcolsep}{3pt}
    \caption{\textbf{Model sizes and training horizons.}
    Active and total parameter counts include both untied vocabulary matrices. The LatentMoE row applies to both Muon and Spectron. Exact architectures are given in Appendix~\ref{app:architectures}.}
    \label{tab:experiment-summary}
    \begin{tabular}{@{}llrrr@{}}
        \toprule
        Reference & Model & Active (M) & Total (M) & Tokens (B) \\
        \midrule
        \smallscale & MoE       & 99.85  & 392.47  & 3.27 \\
                & LatentMoE & 103.72 & 396.35  & 3.17 \\
        \midrule
        \midscale & MoE       & 298.35 & 1411.05 & 7.18 \\
                & LatentMoE & 310.97 & 1423.67 & 6.93 \\
        \midrule
        \largescale & MoE       & 503.77 & 2510.35 & 10.46 \\
                & LatentMoE & 525.01 & 2531.59 & 10.09 \\
        \bottomrule
    \end{tabular}
\end{table}

\begin{table*}[!t]
    \centering
    \small
    \caption{\textbf{Main results under matched training compute.}
    Bold marks the better optimizer on the same LatentMoE architecture;
    the full-rank MoE is shown as a reference.}
    \label{tab:main-results}
    \setlength{\tabcolsep}{5pt}
    \begin{tabular}{lllcccrr}
        \toprule
        Scale & Architecture & Optimizer & $(E,K)$
        & Base LR & FFN LR ($\eta_{\mathrm{ffn}}$) & Val. CE $\downarrow$ & Val. PPL $\downarrow$ \\
        \midrule
        \smallscale
        & Full-rank MoE
        & Muon
        & $(64,8)$
        & $0.007$ &
        & 2.7414 & 15.51 \\
        \cmidrule(lr){2-8}
        & LatentMoE
        & Muon (shared LR)
        & $(256,32)$
        & $0.007$ &
        & 2.7667 & 15.91 \\
        & LatentMoE
        & Spectron
        & $(256,32)$
        & $0.007$ & $0.1$
        & \textbf{2.7522} & \textbf{15.68} \\
        \midrule
        \midscale
        & Full-rank MoE
        & Muon
        & $(64,8)$
        & $0.005$ &
        & 2.4480 & 11.57 \\
        \cmidrule(lr){2-8}
        & LatentMoE
        & Muon (shared LR)
        & $(256,32)$
        & $0.007$ &
        & 2.4741 & 11.87 \\
        & LatentMoE
        & Spectron
        & $(256,32)$
        & $0.005$ & $0.05$
        & \textbf{2.4593} & \textbf{11.70} \\
        \midrule
        \largescale
        & Full-rank MoE
        & Muon
        & $(64,8)$
        & $0.005$ &
        & 2.3443 & 10.43 \\
        \cmidrule(lr){2-8}
        & LatentMoE
        & Muon (shared LR)
        & $(256,32)$
        & $0.005$ &
        & 2.3639 & 10.63 \\
        & LatentMoE
        & Spectron
        & $(256,32)$
        & $0.005$ & $0.05$
        & \textbf{2.3506} & \textbf{10.49} \\
        \bottomrule
    \end{tabular}
\end{table*}

\paragraph{Training and compute.} We pretrain on FineWeb v1.4.0~\citep{penedo2024fineweb} dataset. We use the $32{,}000$-token Llama-2 tokenizer~\citep{touvron2023llama2}, whose relatively small vocabulary prevents the embedding and output matrices from dominating the active-parameter count at the model scales considered. Training uses sequence length $2048$ and a global batch of $512$ sequences, corresponding to $1{,}048{,}576$ tokens per optimization step.

We use the Joint MoE scaling-law formula~\citep{ludziejewski2025joint} to determine the training-token allocation, and hence the training FLOP budget, for the \smallscale{} standard MoE reference. Although the original fit uses a different routing configuration, a local IsoFLOP sweep at this budget finds that the $100$M-active model performs best among the tested $75$M-, $100$M-, and $125$M-active standard MoE configurations. We use the same formula to set the budgets for the \midscale{} and \largescale{} standard MoE references. Within each reference scale, models are matched in estimated total training FLOPs. Because LatentMoE preserves the standard MoE's routed expert-projection cost while using a larger router and shared latent projections, it requires slightly more FLOPs per token and therefore processes slightly fewer training tokens under the same compute budget. Further details are provided in Appendices~\ref{app:compute} and~\ref{app:isoflop}.

Models are implemented in TorchTitan~\citep{liang2025torchtitan} and trained in BF16 mixed precision on four NVIDIA GPUs per run. The \smallscale{} experiments use A100 GPUs, while the \midscale{} and \largescale{} experiments use H100 GPUs.

\paragraph{Optimization.} Nemotron 3 Super trains LatentMoE with AdamW~\citep{nvidia2026nemotron3super}, whereas Kimi K3 uses Muon~\citep{kimi2026k3}. More recently, \citet{khona2026soap} show that Muon matches or outperforms AdamW as batch size scales, including on a hybrid LatentMoE model. We therefore adopt Muon as our primary baseline. Attention matrices use Muon~\citep{jordan2024muon} in all models. The full-rank MoE and LatentMoE Muon baselines also use Muon for their feed-forward matrices, whereas our LatentMoE Spectron variant applies the extension in Sec.~\ref{sec:spectron-latentmoe} to its feed-forward parameters. For all Muon updates, we replace the original scaling of \citet{jordan2024muon} with the update-RMS scaling of \citet{liu2025muon}. Embeddings, the language-model head, routers, and normalization parameters use AdamW~\citep{loshchilov2019decoupled} in all our models. Following \citet{qwen2026design}, who report increased early-training fluctuations when applying Muon to the MoE router, we keep the router on AdamW. This reduces a potential source of instability outside the factorized expert path and makes our stability comparisons more focused on the LatentMoE parameterization.

We use $5\%$ linear warmup followed by cosine decay~\citep{loshchilov2017sgdr} to $10\%$ of the peak learning rate. At each scale, we first tune the full-rank MoE with Muon. For Spectron, we retain the selected full-rank Muon learning rate as the base rate for all non-FFN parameter groups and tune only the effective-weight FFN learning rate $\eta_{\mathrm{ffn}}$. At \smallscale{}, a broader grid search found that retaining the full-rank Muon rate and tuning only $\eta_{\mathrm{ffn}}$ produced the strongest Spectron configuration, so we use this as our default strategy at the larger scales. Separately, we tune the LatentMoE Muon baseline using a single learning rate shared across all parameter groups. In Tables~\ref{tab:main-results} and~\ref{tab:kimi-comparison}, Base LR denotes the peak rate for all non-FFN parameter groups, while FFN LR denotes $\eta_{\mathrm{ffn}}$. We select learning rates and weight decay using final-checkpoint cross-entropy on the held-out $100$M-token FineWeb validation stream described below. Appendix~\ref{app:optimization} provides the complete search details.

We report final-checkpoint cross-entropy and perplexity on a held-out validation set containing $100{,}139{,}008$ tokens from FineWeb v1.4.0~\citep{penedo2024fineweb}. Perplexities and percentage differences are calculated from unrounded cross-entropies; displayed values are rounded only after these calculations.

\subsection{Validation Performance Across Scale}
\label{sec:main-results}

\begin{figure*}[!t]
    \centering
    \begin{subfigure}[t]{0.49\textwidth}
        \centering
        \includegraphics[width=\linewidth]{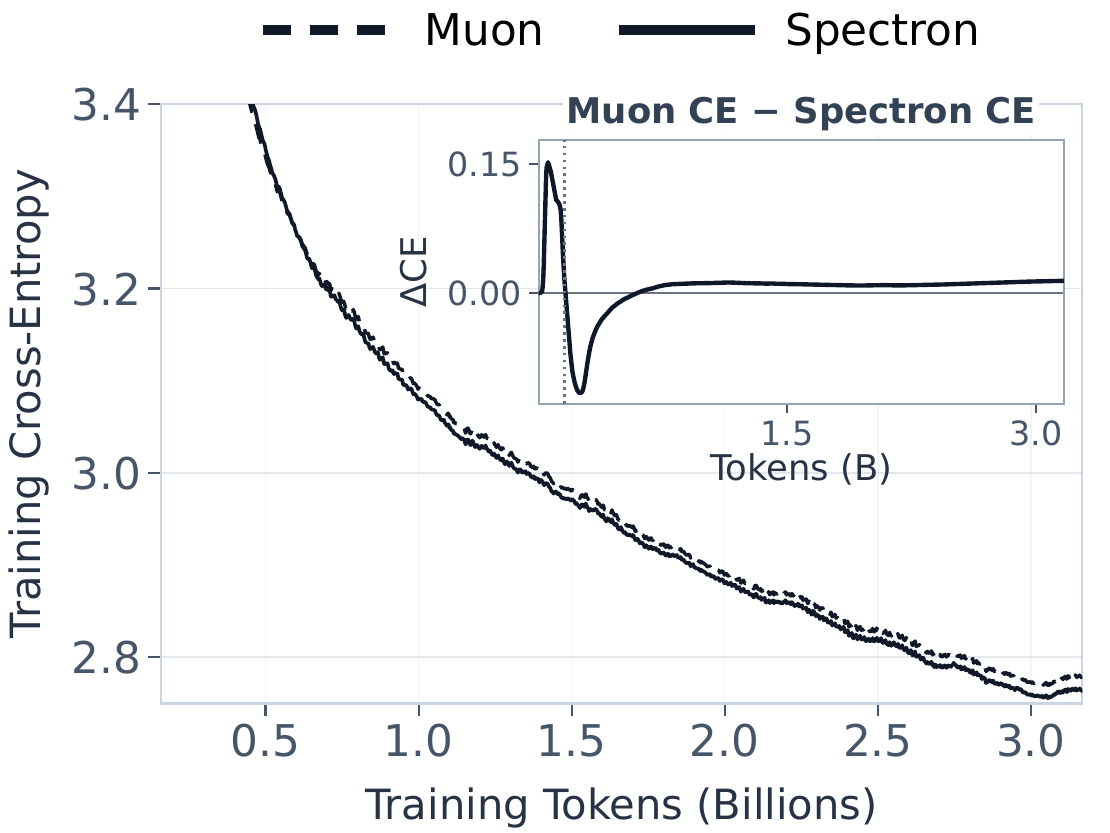}
        \caption{\smallscale{} reference}
        \label{fig:latentmoe_loss_100m}
    \end{subfigure}
    \hfill
    \begin{subfigure}[t]{0.49\textwidth}
        \centering
        \includegraphics[width=\linewidth]{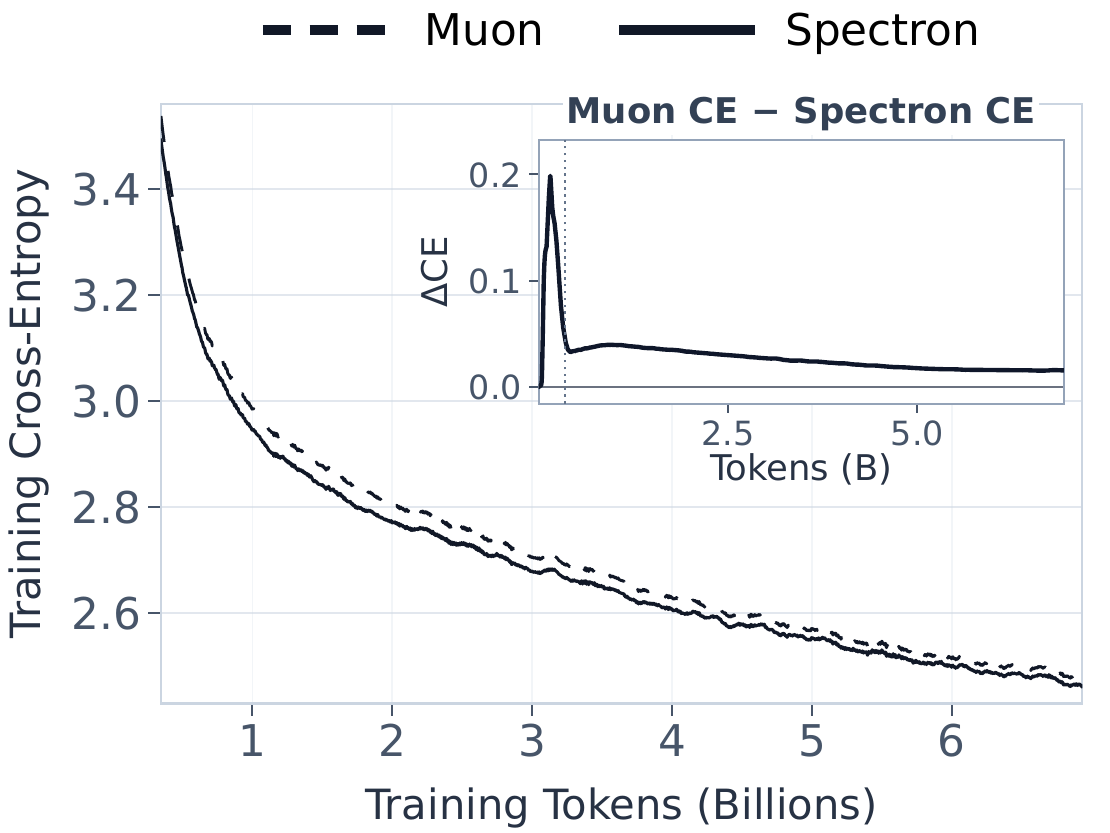}
        \caption{\midscale{} reference}
        \label{fig:latentmoe_loss_300m}
    \end{subfigure}
    \par\medskip
    \begin{subfigure}[t]{0.49\textwidth}
        \centering
        \includegraphics[width=\linewidth]{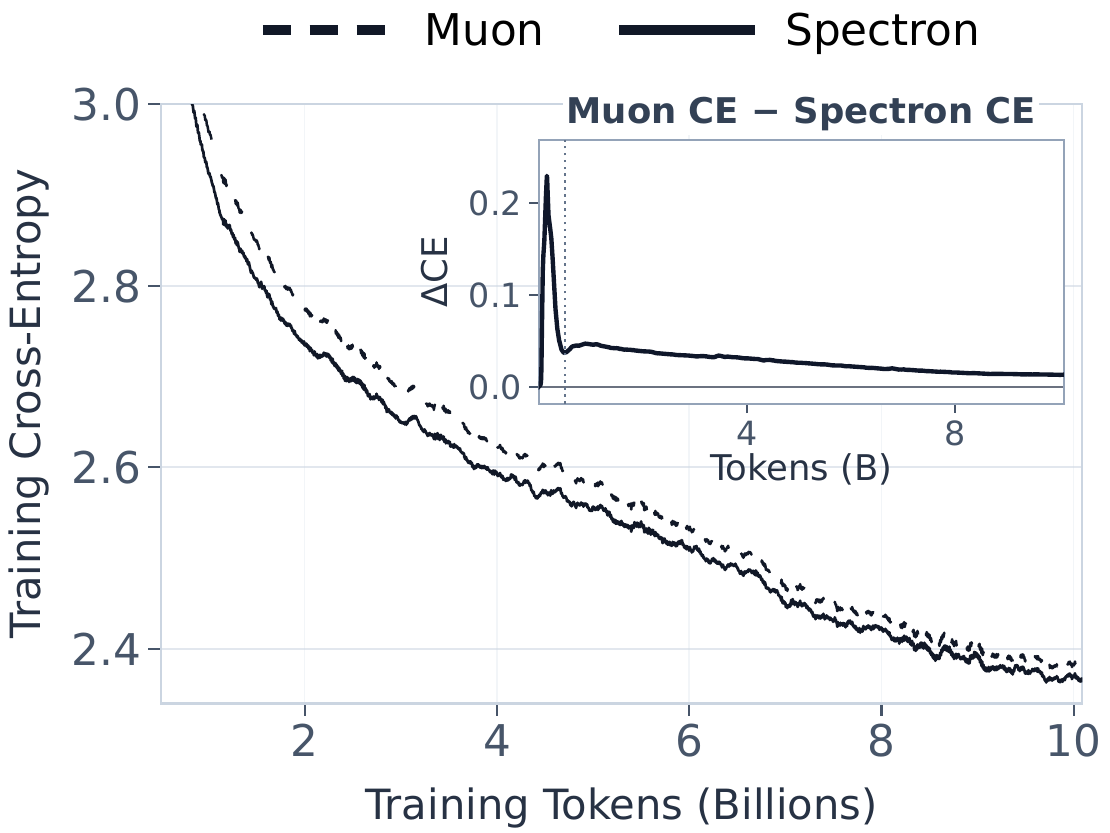}
        \caption{\largescale{} reference}
        \label{fig:latentmoe_loss_500m}
    \end{subfigure}
    \caption{\textbf{LatentMoE training cross-entropy across scales.}
    Main panels show the post-warmup 100-step trailing mean of training
    cross-entropy. Insets show the difference between the same smoothed curves,
    $\mathrm{CE}_{\mathrm{Muon}}-\mathrm{CE}_{\mathrm{Spectron}}$, over the full
    training schedule (positive values favor Spectron). Muon denotes the
    shared-LR baseline.}
    \label{fig:latentmoe_training_loss}
\end{figure*}

Table~\ref{tab:main-results} compares the full-rank MoE references with LatentMoE trained using Muon and Spectron under matched training compute. Spectron improves on the tuned shared-LR Muon baseline at every scale. At \smallscale{}, validation cross-entropy falls from $2.7667$ to $2.7522$, a $1.439\%$ reduction in perplexity. At \midscale{}, it falls from $2.4741$ to $2.4593$, a $1.473\%$ perplexity reduction; at \largescale{}, it falls from $2.3639$ to $2.3506$, a $1.327\%$ reduction. Thus, the perplexity gain exceeds $1\%$ throughout the three-scale study. Relative to the corresponding full-rank MoE references, Spectron's perplexity is higher by $1.086\%$, $1.137\%$, and $0.627\%$, respectively. Figure~\ref{fig:latentmoe_training_loss} shows the corresponding training trajectories.

\subsection{Split-LR Muon Controls}
\label{sec:split-lr-muon}

\begin{figure*}[!t]
    \centering
    \includegraphics[width=0.82\textwidth]
        {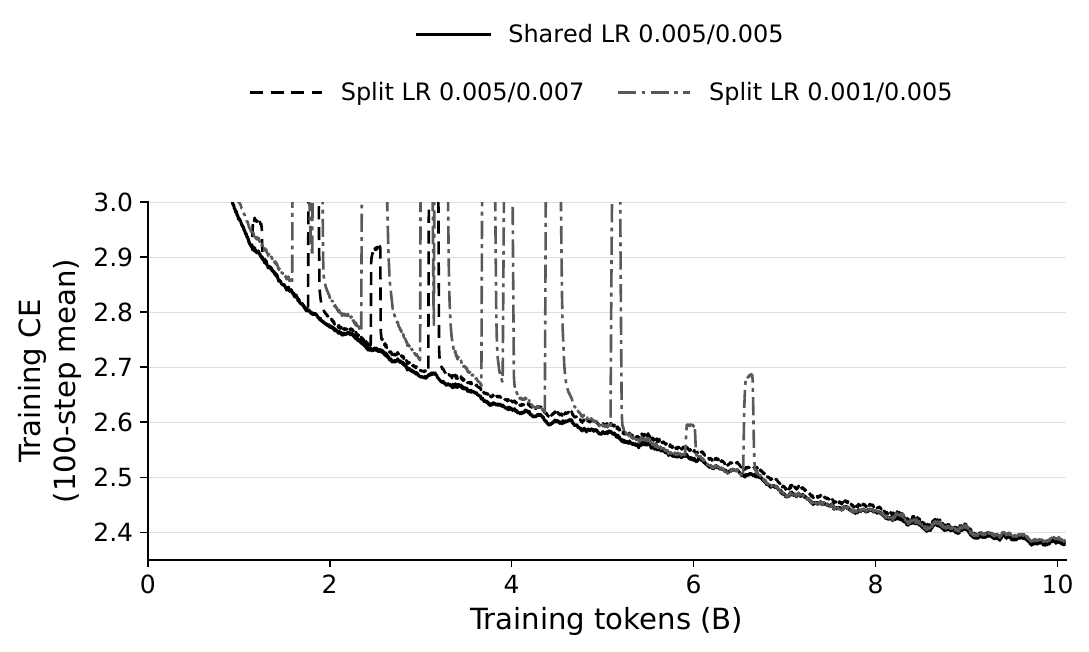}
    \caption{\textbf{Split-LR Muon controls at the \largescale{} reference scale.}
    Training cross-entropy for the shared-LR Muon baseline and two split-LR
    settings, shown as a 100-step trailing mean. Legend labels give the
    base/FFN peak learning rates.}
    \label{fig:split-muon-500m}
\end{figure*}

To test whether Spectron's gain comes simply from assigning the FFN factors a separate learning rate, we also examine split-LR Muon. At \midscale{}, some settings in the learning-rate sweep exhibit isolated loss spikes. At \largescale{}, these instabilities become substantially more severe: both completed split-LR settings exhibit repeated large training-loss spikes and finish with worse validation loss than shared-LR Muon and Spectron (Fig.~\ref{fig:split-muon-500m}). Notably, this occurs even for the $0.001/0.005$ setting, which lowers the base rate while keeping the FFN rate equal to the selected shared-Muon rate. We therefore use independently tuned shared-LR Muon as our primary baseline.

\subsection{Relative Learning-Rate Stress Tests}
\label{sec:lr-stress}

Following \citet{wortsman2024smallscale}, we stress-test each optimizer by multiplying its tuned learning rates by a common factor. For Muon, the multiplier scales the single learning rate shared by all parameter groups. For Spectron, it scales both the base learning rate and the effective-weight FFN learning rate. The latter is scaled before it is mapped to Spectron's norm-dependent factor learning rates. The runs therefore do not match instantaneous FFN factor updates: Spectron can reduce its factor learning rates as the factor norms grow. Instead, they compare how the complete optimization recipes respond to the same multiplier on their tuned learning rates. All other training settings are held fixed.

\begin{figure*}[!t]
    \centering
    \includegraphics[width=\textwidth]
        {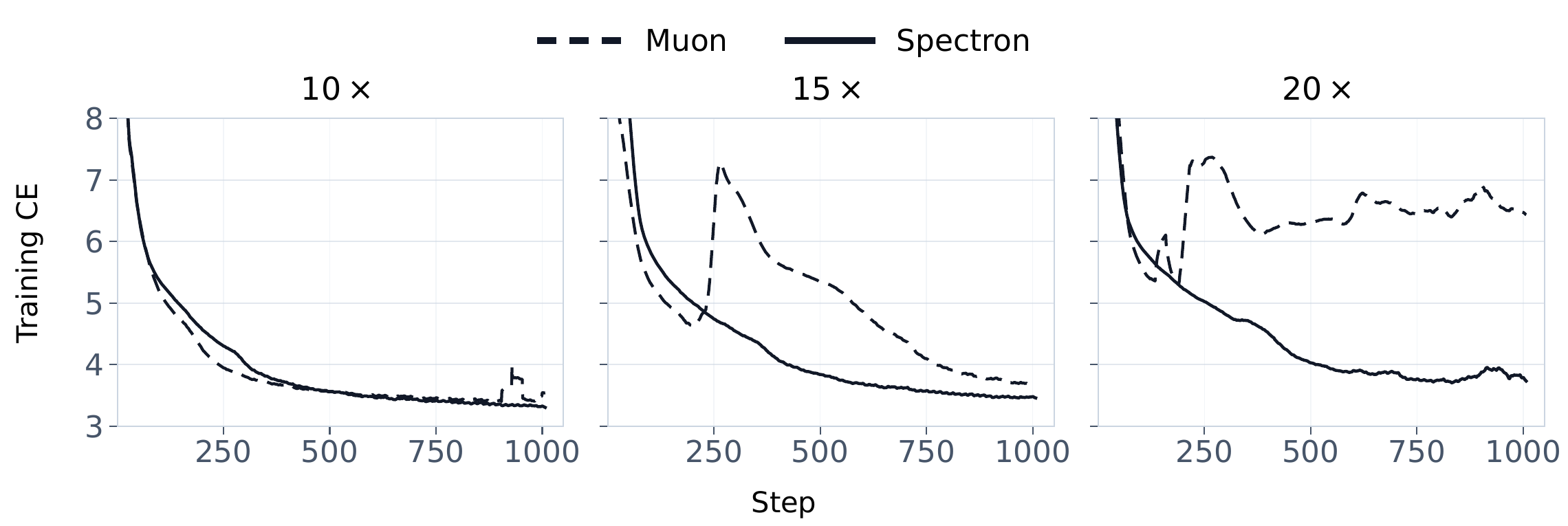}
    \caption{\textbf{Learning-rate stress tests for LatentMoE at the \smallscale{} reference scale.}
    Training cross-entropy (25-step trailing mean) with all learning-rate
    groups scaled by the indicated multiple of each optimizer's tuned rates.}
    \label{fig:lr-stress-loss}
\end{figure*}

Figure~\ref{fig:lr-stress-loss} shows the resulting trajectories at the \smallscale{} reference scale over the first third of the training-token budget at $10\times$, $15\times$, and $20\times$ the tuned learning rates. Muon exhibits loss spikes that occur earlier and become more severe as the multiplier increases, progressing to a sustained high-loss regime at $20\times$. Spectron's training loss also increases with the multiplier, but it shows no loss spikes over the same interval. As examined below for the $15\times$ runs, Spectron's effective expert-update norms level off and its internal activation RMS remains controlled, consistent with the update and activation control reported for native low-rank Transformers by \citet{janson2026spectron}.

\begin{figure*}[!t]
\centering
\begin{subfigure}[t]{0.49\textwidth}
    \centering
    \includegraphics[width=\linewidth]{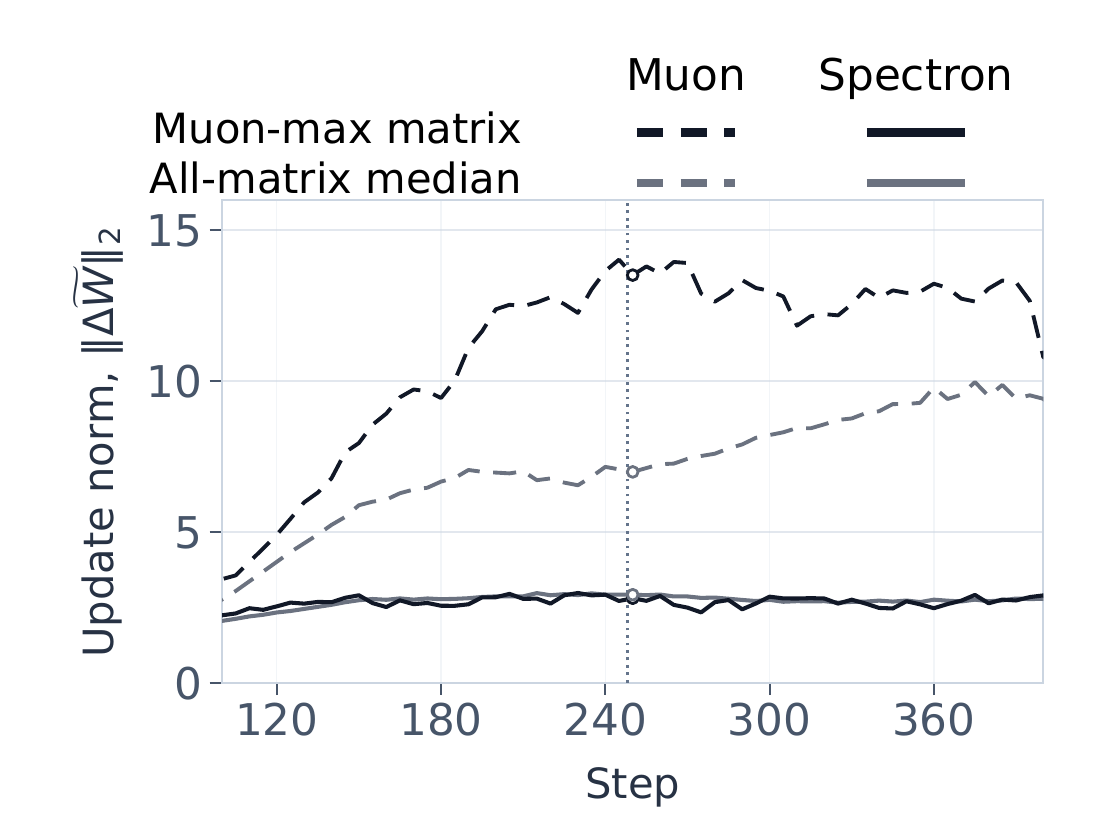}
    \caption{Effective expert-update norms}
    \label{fig:lr-stress-update-norms}
\end{subfigure}
\hfill
\begin{subfigure}[t]{0.49\textwidth}
    \centering
    \includegraphics[width=\linewidth]{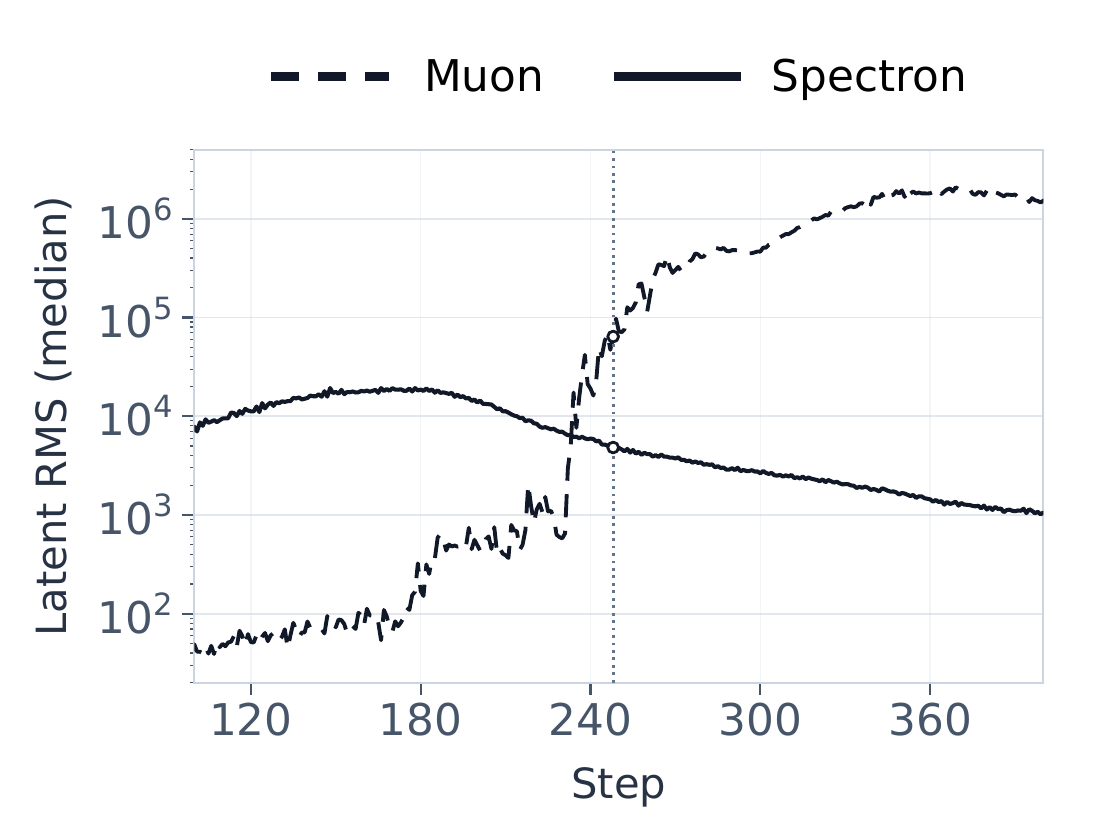}
    \caption{Latent-aggregate RMS}
    \label{fig:lr-stress-latent-rms}
\end{subfigure}
\caption{\textbf{Internal dynamics of LatentMoE at the \smallscale{} reference scale.}
(a) Three-step power-iteration estimates of the exact composed-update
spectral norm \(\|\Delta\widetilde W\|_2\): median across all 10,752 matrices
(gray) and the fixed matrix with the largest Muon update at step 250 (dark;
layer 4, W2, expert 39).
(b) Median router-weighted latent-aggregate RMS across layers (log scale).
Both panels use $15\times$ the tuned learning rates.
Muon is dashed and Spectron solid; the vertical dotted line marks
Muon's loss peak at step 248.}
\label{fig:lr-stress-diagnostics}
\end{figure*}

We examine the internal dynamics of the \(15\times\) runs in Fig.~\ref{fig:lr-stress-diagnostics}. For each effective expert matrix, we measure the exact composed update \(\Delta\widetilde W=(A+\Delta A)(B+\Delta B)^\top-AB^\top\), including both first-order terms and \(\Delta A\Delta B^\top\). At step 250, the recorded sample nearest Muon's loss spike, the median three-step power-iteration estimate of \(\|\Delta\widetilde W\|_2\) across all 10,752 matrices is \(2.40\times\) larger for Muon than for Spectron. Muon's update norm begins below Spectron's, crosses it between steps 75 and 100, and continues to grow while Spectron's levels off. Selecting the matrix solely by the largest Muon update at that step gives a \(4.83\times\) larger update under Muon than under Spectron. Muon's median latent-aggregate RMS at the loss peak is also \(13.3\times\) higher. Spectron's latent RMS is initially higher, plausibly reflecting its different norm-dependent factor-update scale, but subsequently declines. Muon's initially smaller RMS instead grows rapidly after step 200. Around Muon's loss spike, its effective expert-update norms and latent-aggregate RMS grow sharply, whereas Spectron's update norms level off, its latent-aggregate RMS declines, and its loss does not spike.

\subsection{Architectural and Optimizer Stabilization}
\label{sec:architectural-stabilization}

\citet{kimi2026k3} address LatentMoE training instability by replacing SwiGLU with bounded SiTU-GLU and applying RMSNorm to the latent expert aggregate before the shared up-projection. For comparison, we apply both architectural modifications to a Muon-optimized LatentMoE. Unlike these architectural modifications, our Spectron extension controls parameter updates without changing the forward computation.

\begin{table}[!t]
    \centering
    \small
    \caption{\textbf{Architectural versus optimizer stabilization for LatentMoE.}
    All methods use $256$ experts, top-$32$ routing, and matched compute.
    Learning rates are shown as base/FFN; ``--'' denotes a shared rate.}
    \label{tab:kimi-comparison}
    \setlength{\tabcolsep}{2.5pt}
    \begin{tabular}{llccc}
        \toprule
        Scale & Method & LRs & CE $\downarrow$ & PPL $\downarrow$ \\
        \midrule
        \smallscale & Muon & $0.007/\text{--}$ & 2.7667 & 15.91 \\
        & Kimi K3 & $0.005/\text{--}$ & 2.7664 & 15.90 \\
        & Spectron & $0.007/0.1$ & \textbf{2.7522} & \textbf{15.68} \\
        \midrule
        \midscale & Muon & $0.007/\text{--}$ & 2.4741 & 11.87 \\
        & Kimi K3 & $0.005/\text{--}$ & \textbf{2.4553} & \textbf{11.65} \\
        & Spectron & $0.005/0.05$ & 2.4593 & 11.70 \\
        \midrule
        \largescale & Muon & $0.005/\text{--}$ & 2.3639 & 10.63 \\
        & Kimi K3 & $0.005/\text{--}$ & \textbf{2.3438} & \textbf{10.42} \\
        & Spectron & $0.005/0.05$ & 2.3506 & 10.49 \\
        \bottomrule
    \end{tabular}
\end{table}

At each scale, we retain the same dimensions, routing, and training budget, and independently retune the Muon learning rate. We exclude Quantile Balancing, which targets router load balancing. As shown in Table~\ref{tab:kimi-comparison}, at \smallscale{}, the Kimi K3 baseline matches standard Muon ($15.90$ versus $15.91$ PPL), while Spectron is $1.415\%$ lower. At \midscale{} and \largescale{}, the Kimi K3 baseline is $0.397\%$ and $0.676\%$ lower than Spectron, respectively. Spectron is therefore competitive across the scales considered.

\FloatBarrier

\section{Conclusion}

We extend Spectron to LatentMoE. Across matched-compute experiments at \smallscale{}, \midscale{}, and \largescale{}, Spectron reduces validation perplexity by more than $1\%$ relative to Muon at every scale. In elevated-learning-rate stress tests, Muon's loss spikes coincide with growing effective expert-update norms and internal activations, while Spectron better controls both quantities and exhibits no loss spikes of comparable magnitude over the same interval. Spectron also achieves competitive perplexity relative to Muon with Kimi K3's architectural stabilizers, without modifying the forward computation.

Evaluating Spectron at larger scales and investigating whether optimizer-level and architectural stabilization are complementary remain important directions for future work.

\section*{Acknowledgements}
JZ, DA and EO were supported by the PEPR IA SHARP grant (ANR-23-PEIA-0008). EB and PJ acknowledge funding from FRQNT (\url{https://doi.org/10.69777/2002414}) and NSERC. We thank GENCI for access to the Jean Zay HPC/AI resources of IDRIS under allocations AD011015884R1, AD011016641R1, and AD011017766, and the Digital Research Alliance of Canada for computational resources.

\section*{Impact Statement}
This work contributes to improving the stability and efficiency of large language model training. Our contribution is methodological, and its broader societal implications are shared with existing approaches to efficient language model training.

\section*{Reproducibility Statement}
Architecture and initialization details are provided in Appendix~\ref{app:architectures}, optimization details in Appendix~\ref{app:optimization}, compute accounting in Appendix~\ref{app:compute}, and local IsoFLOP validation in Appendix~\ref{app:isoflop}.

\section*{AI Disclosure Statement}
The research idea, mathematical derivations, and implementation of the optimizer's update rule were developed by the authors. Codex assisted with TorchTitan integration, FSDP support, testing, and experimental monitoring and visualization. ChatGPT was used to discuss experimental configurations, check the coverage of related work, and assist with manuscript drafting and revision. All AI-assisted outputs were reviewed and verified by the authors, who take responsibility for the final content.

\FloatBarrier
\bibliographystyle{icml2027}
\bibliography{references}

\begin{thebibliography}{33}
\providecommand{\natexlab}[1]{#1}
\providecommand{\url}[1]{\texttt{#1}}
\expandafter\ifx\csname urlstyle\endcsname\relax
  \providecommand{\doi}[1]{doi: #1}\else
  \providecommand{\doi}{doi: \begingroup \urlstyle{rm}\Url}\fi

\bibitem[Ahmed \& Oyallon(2026)Ahmed and Oyallon]{ahmed2026know}
Ahmed, D. and Oyallon, E.
\newblock Know what you need: Efficient activation checkpointing.
\newblock In \emph{The Fortieth Annual Conference on Neural Information Processing Systems}, 2026.
\newblock URL \url{https://arxiv.org/abs/2611.09614}.

\bibitem[Comanici et~al.(2025)]{comanici2025gemini25pushingfrontier}
Comanici, G. et~al.
\newblock Gemini 2.5: Pushing the frontier with advanced reasoning, multimodality, long context, and next generation agentic capabilities, 2025.
\newblock URL \url{https://arxiv.org/abs/2507.06261}.

\bibitem[Elango et~al.(2026)Elango, Bhatia, Waleffe, Shafipour, Asida, Khattar, Assaf, Golub, Guman, Mitra, Zhao, Borkar, Zilberstein, Patwary, Shoeybi, and Darvish~Rouhani]{elango2026latentmoe}
Elango, V., Bhatia, N., Waleffe, R., Shafipour, R., Asida, T., Khattar, A., Assaf, N., Golub, M., Guman, J., Mitra, T., Zhao, R., Borkar, R., Zilberstein, R., Patwary, M., Shoeybi, M., and Darvish~Rouhani, B.
\newblock Revisiting efficiency–accuracy scaling in mixture-of-experts architectures.
\newblock In Zhang, T., Dudik, M., Jaggi, M., Agarwal, A., Li, S., Schuurmans, D., Zhu, J., Berkenkamp, F., Dong, H., and Bietti, A. (eds.), \emph{Proceedings of the 43rd International Conference on Machine Learning}, volume 306 of \emph{Proceedings of Machine Learning Research}, pp.\  27809--27821. PMLR, 06--11 Jul 2026.
\newblock URL \url{https://proceedings.mlr.press/v306/elango26a.html}.

\bibitem[Hu et~al.(2022)Hu, Shen, Wallis, Allen-Zhu, Li, Wang, Wang, and Chen]{hu2022lora}
Hu, E.~J., Shen, Y., Wallis, P., Allen-Zhu, Z., Li, Y., Wang, S., Wang, L., and Chen, W.
\newblock Lo{RA}: Low-rank adaptation of large language models.
\newblock In \emph{International Conference on Learning Representations}, 2022.
\newblock URL \url{https://openreview.net/forum?id=nZeVKeeFYf9}.

\bibitem[Janson et~al.(2026{\natexlab{a}})Janson, Oyallon, and Belilovsky]{janson2026learned}
Janson, P., Oyallon, E., and Belilovsky, E.
\newblock Learned subspace compression for communication-efficient pipeline parallelism.
\newblock \emph{arXiv preprint arXiv:2606.05484}, 2026{\natexlab{a}}.

\bibitem[Janson et~al.(2026{\natexlab{b}})Janson, Oyallon, and Belilovsky]{janson2026spectron}
Janson, P., Oyallon, E., and Belilovsky, E.
\newblock Stabilizing native low-rank {LLM} pretraining.
\newblock In \emph{Proceedings of the 43rd International Conference on Machine Learning}, volume 306 of \emph{Proceedings of Machine Learning Research}, pp.\  50830--50852. PMLR, 06--11 Jul 2026{\natexlab{b}}.
\newblock URL \url{https://proceedings.mlr.press/v306/janson26a.html}.

\bibitem[Jordan et~al.(2024)Jordan, Jin, Boza, You, Cesista, Newhouse, and Bernstein]{jordan2024muon}
Jordan, K., Jin, Y., Boza, V., You, J., Cesista, F., Newhouse, L., and Bernstein, J.
\newblock Muon: An optimizer for hidden layers in neural networks, 2024.
\newblock URL \url{https://kellerjordan.github.io/posts/muon/}.

\bibitem[Khodak et~al.(2021)Khodak, Tenenholtz, Mackey, and Fusi]{khodak2021initialization}
Khodak, M., Tenenholtz, N.~A., Mackey, L., and Fusi, N.
\newblock Initialization and regularization of factorized neural layers.
\newblock In \emph{International Conference on Learning Representations}, 2021.
\newblock URL \url{https://openreview.net/forum?id=KTlJT1nof6d}.

\bibitem[Khona et~al.(2026)Khona, Vavre, Wang, Fu, Wu, Chrzanowski, Catanzaro, Mudigere, Pool, Lightstone, Shoeybi, Patwary, Tajbakhsh, and Blankevoort]{khona2026soap}
Khona, M., Vavre, A., Wang, B., Fu, D., Wu, H., Chrzanowski, M., Catanzaro, B., Mudigere, D., Pool, J., Lightstone, M., Shoeybi, M., Patwary, M., Tajbakhsh, N., and Blankevoort, T.
\newblock {SOAP}, {Muon}, and beyond: Pushing {LLM} pretraining scales, 2026.
\newblock URL \url{https://arxiv.org/abs/2607.20548}.

\bibitem[{Kimi Team}(2026)]{kimi2026k3}
{Kimi Team}.
\newblock {Kimi K3}: Open frontier intelligence, 2026.
\newblock URL \url{https://arxiv.org/abs/2607.24653}.

\bibitem[Kopyshevskiy et~al.(2026)Kopyshevskiy, Th{é}rien, Pinto, and Oyallon]{kopyshevskiy2026lacco}
Kopyshevskiy, D., Th{é}rien, B., Pinto, N., and Oyallon, E.
\newblock {LACCO}: Local accumulation with computation--communication overlap, 2026.
\newblock URL \url{https://arxiv.org/abs/2611.17991}.

\bibitem[Liang et~al.(2025)Liang, Liu, Wright, Constable, Gu, Huang, Zhang, Feng, Huang, Wang, Purandare, Nadathur, and Idreos]{liang2025torchtitan}
Liang, W., Liu, T., Wright, L., Constable, W., Gu, A., Huang, C.-C., Zhang, I., Feng, W., Huang, H., Wang, J., Purandare, S.~J., Nadathur, G., and Idreos, S.
\newblock {TorchTitan}: One-stop {PyTorch} native solution for production ready {LLM} pretraining.
\newblock In \emph{The Thirteenth International Conference on Learning Representations}, 2025.
\newblock URL \url{https://openreview.net/forum?id=SFN6Wm7YBI}.

\bibitem[Liu et~al.(2025)Liu, Su, Yao, Jiang, Lai, Du, Qin, Xu, Lu, Yan, Chen, Zheng, Liu, Liu, Yin, He, Zhu, Wang, Wang, Dong, Zhang, Kang, Zhang, Xu, Zhang, Wu, Zhou, and Yang]{liu2025muon}
Liu, J., Su, J., Yao, X., Jiang, Z., Lai, G., Du, Y., Qin, Y., Xu, W., Lu, E., Yan, J., Chen, Y., Zheng, H., Liu, Y., Liu, S., Yin, B., He, W., Zhu, H., Wang, Y., Wang, J., Dong, M., Zhang, Z., Kang, Y., Zhang, H., Xu, X., Zhang, Y., Wu, Y., Zhou, X., and Yang, Z.
\newblock Muon is scalable for {LLM} training, 2025.
\newblock URL \url{https://arxiv.org/abs/2502.16982}.

\bibitem[Loshchilov \& Hutter(2017)Loshchilov and Hutter]{loshchilov2017sgdr}
Loshchilov, I. and Hutter, F.
\newblock {SGDR}: Stochastic gradient descent with warm restarts.
\newblock In \emph{International Conference on Learning Representations}, 2017.
\newblock URL \url{https://openreview.net/forum?id=Skq89Scxx}.

\bibitem[Loshchilov \& Hutter(2019)Loshchilov and Hutter]{loshchilov2019decoupled}
Loshchilov, I. and Hutter, F.
\newblock Decoupled weight decay regularization.
\newblock In \emph{International Conference on Learning Representations}, 2019.
\newblock URL \url{https://openreview.net/forum?id=Bkg6RiCqY7}.

\bibitem[Ludziejewski et~al.(2024)Ludziejewski, Krajewski, Adamczewski, Pi\'{o}ro, Krutul, Antoniak, Ciebiera, Kr\'{o}l, Odrzyg\'{o}\'{z}d\'{z}, Sankowski, Cygan, and Jaszczur]{krajewski2024scalinglawsfinegrainedmixture}
Ludziejewski, J., Krajewski, J., Adamczewski, K., Pi\'{o}ro, M., Krutul, M., Antoniak, S., Ciebiera, K., Kr\'{o}l, K., Odrzyg\'{o}\'{z}d\'{z}, T., Sankowski, P., Cygan, M., and Jaszczur, S.
\newblock Scaling laws for fine-grained mixture of experts.
\newblock In Salakhutdinov, R., Kolter, Z., Heller, K., Weller, A., Oliver, N., Scarlett, J., and Berkenkamp, F. (eds.), \emph{Proceedings of the 41st International Conference on Machine Learning}, volume 235 of \emph{Proceedings of Machine Learning Research}, pp.\  33270--33288. PMLR, 21--27 Jul 2024.
\newblock URL \url{https://proceedings.mlr.press/v235/ludziejewski24a.html}.

\bibitem[Ludziejewski et~al.(2025)Ludziejewski, Pi\'{o}ro, Krajewski, Stefaniak, Krutul, Ma{\l}a\'{s}nicki, Cygan, Sankowski, Adamczewski, Mi{\l}o\'{s}, and Jaszczur]{ludziejewski2025joint}
Ludziejewski, J., Pi\'{o}ro, M., Krajewski, J., Stefaniak, M., Krutul, M., Ma{\l}a\'{s}nicki, J., Cygan, M., Sankowski, P., Adamczewski, K., Mi{\l}o\'{s}, P., and Jaszczur, S.
\newblock Joint {M}o{E} scaling laws: Mixture of experts can be memory efficient.
\newblock In \emph{Proceedings of the 42nd International Conference on Machine Learning}, volume 267 of \emph{Proceedings of Machine Learning Research}, pp.\  41056--41073. PMLR, 13--19 Jul 2025.
\newblock URL \url{https://proceedings.mlr.press/v267/ludziejewski25a.html}.

\bibitem[Nabli et~al.(2025)Nabli, Fournier, Erbacher, Serrano, Belilovsky, and Oyallon]{nabli2026acco}
Nabli, A., Fournier, L., Erbacher, P., Serrano, L., Belilovsky, E., and Oyallon, E.
\newblock {ACCO}: Accumulate while you communicate for communication-overlapped sharded {LLM} training.
\newblock In \emph{Advances in Neural Information Processing Systems}, volume 38, Main Conference, pp.\  69278--69305. Curran Associates, Inc., 2025.
\newblock \doi{10.52202/085713-2329}.

\bibitem[{NVIDIA}(2026{\natexlab{a}})]{nvidia2026nemotron3super}
{NVIDIA}.
\newblock {Nemotron 3 Super}: Open, efficient mixture-of-experts hybrid mamba-transformer model for agentic reasoning.
\newblock \emph{arXiv preprint arXiv:2604.12374}, 2026{\natexlab{a}}.

\bibitem[{NVIDIA}(2026{\natexlab{b}})]{nvidia_nemotron_3_ultra_2026}
{NVIDIA}.
\newblock {Nemotron 3 Ultra}: Open, efficient mixture-of-experts hybrid mamba-transformer model for agentic reasoning, 2026{\natexlab{b}}.
\newblock URL \url{https://arxiv.org/abs/2606.15007}.

\bibitem[OpenAI(2025)]{openai2025gptoss120bgptoss20bmodel}
OpenAI.
\newblock gpt-oss-120b \& gpt-oss-20b model card, 2025.
\newblock URL \url{https://arxiv.org/abs/2508.10925}.

\bibitem[Penedo et~al.(2024)Penedo, Kydl\'{\i}\v{c}ek, Ben~Allal, Lozhkov, Mitchell, Raffel, Von~Werra, and Wolf]{penedo2024fineweb}
Penedo, G., Kydl\'{\i}\v{c}ek, H., Ben~Allal, L., Lozhkov, A., Mitchell, M., Raffel, C., Von~Werra, L., and Wolf, T.
\newblock The {FineWeb} datasets: Decanting the web for the finest text data at scale.
\newblock In Globerson, A., Mackey, L., Belgrave, D., Fan, A., Paquet, U., Tomczak, J., and Zhang, C. (eds.), \emph{Advances in Neural Information Processing Systems}, volume~37, pp.\  30811--30849. Curran Associates, Inc., 2024.
\newblock \doi{10.52202/079017-0970}.

\bibitem[Pethick et~al.(2025)Pethick, Xie, Antonakopoulos, Zhu, Silveti-Falls, and Cevher]{pethick2025lmo}
Pethick, T., Xie, W., Antonakopoulos, K., Zhu, Z., Silveti-Falls, A., and Cevher, V.
\newblock Training deep learning models with norm-constrained {LMO}s.
\newblock In Singh, A., Fazel, M., Hsu, D., Lacoste-Julien, S., Berkenkamp, F., Maharaj, T., Wagstaff, K., and Zhu, J. (eds.), \emph{Proceedings of the 42nd International Conference on Machine Learning}, volume 267 of \emph{Proceedings of Machine Learning Research}, pp.\  49069--49104. PMLR, 13--19 Jul 2025.
\newblock URL \url{https://proceedings.mlr.press/v267/pethick25a.html}.

\bibitem[Qiu et~al.(2026)Qiu, Wang, Li, Li, Xu, Wang, Zhang, Men, Mao, Zhang, Zhou, Luo, Huang, Lian, Huang, Chen, Zhang, Xu, Wang, Chen, Wang, Jiang, Yuan, Sun, Jin, Zhang, Wang, Ren, Wang, Zhang, Dong, Cao, Ma, Mao, Zheng, and Liu]{qwen2026design}
Qiu, Z., Wang, Z., Li, X., Li, Y., Xu, Y., Wang, Y., Zhang, H., Men, R., Mao, B., Zhang, C., Zhou, F., Luo, H., Huang, H., Lian, H., Huang, H., Chen, H., Zhang, J., Xu, J., Wang, J., Chen, L., Wang, L., Jiang, L., Yuan, M., Sun, M., Jin, P., Zhang, S., Wang, S., Ren, X., Wang, Y., Zhang, Y., Dong, Y., Cao, Y., Ma, Y., Mao, Y., Zheng, B., and Liu, D.
\newblock On the design of {Qwen3.8-Next} architecture: Evaluation, efficiency, and training stability, 2026.
\newblock URL \url{https://arxiv.org/abs/2608.30320}.

\bibitem[Shazeer et~al.(2017)Shazeer, Mirhoseini, Maziarz, Davis, Le, Hinton, and Dean]{shazeer2017outrageously}
Shazeer, N., Mirhoseini, A., Maziarz, K., Davis, A., Le, Q., Hinton, G., and Dean, J.
\newblock Outrageously large neural networks: The sparsely-gated mixture-of-experts layer.
\newblock In \emph{International Conference on Learning Representations}, 2017.
\newblock URL \url{https://openreview.net/forum?id=B1ckMDqlg}.

\bibitem[Su et~al.(2024)Su, Ahmed, Lu, Pan, Bo, and Liu]{su2024roformer}
Su, J., Ahmed, M., Lu, Y., Pan, S., Bo, W., and Liu, Y.
\newblock {RoFormer}: {Enhanced} transformer with {Rotary} {Position} {Embedding}.
\newblock \emph{Neurocomputing}, 568:\penalty0 127063, February 2024.
\newblock ISSN 09252312.
\newblock \doi{10.1016/j.neucom.2023.127063}.
\newblock URL \url{https://linkinghub.elsevier.com/retrieve/pii/S0925231223011864}.

\bibitem[Tian et~al.(2026)Tian, Chen, Liu, Liu, Zhang, and Zhou]{tian2025greaterleveragescalinglaws}
Tian, C., Chen, K., Liu, J., Liu, Z., Zhang, Z., and Zhou, J.
\newblock Towards greater leverage: Scaling laws for efficient mixture-of-experts language models.
\newblock In \emph{The Fourteenth International Conference on Learning Representations}, 2026.
\newblock URL \url{https://openreview.net/forum?id=7r2lkhDGUj}.

\bibitem[Touvron et~al.(2023)Touvron, Martin, Stone, Albert, Almahairi, Babaei, Bashlykov, Batra, Bhargava, Bhosale, Bikel, Blecher, Ferrer, Chen, Cucurull, Esiobu, Fernandes, Fu, Fu, Fuller, Gao, Goswami, Goyal, Hartshorn, Hosseini, Hou, Inan, Kardas, Kerkez, Khabsa, Kloumann, Korenev, Koura, Lachaux, Lavril, Lee, Liskovich, Lu, Mao, Martinet, Mihaylov, Mishra, Molybog, Nie, Poulton, Reizenstein, Rungta, Saladi, Schelten, Silva, Smith, Subramanian, Tan, Tang, Taylor, Williams, Kuan, Xu, Yan, Zarov, Zhang, Fan, Kambadur, Narang, Rodriguez, Stojnic, Edunov, and Scialom]{touvron2023llama2}
Touvron, H., Martin, L., Stone, K., Albert, P., Almahairi, A., Babaei, Y., Bashlykov, N., Batra, S., Bhargava, P., Bhosale, S., Bikel, D., Blecher, L., Ferrer, C.~C., Chen, M., Cucurull, G., Esiobu, D., Fernandes, J., Fu, J., Fu, W., Fuller, B., Gao, C., Goswami, V., Goyal, N., Hartshorn, A., Hosseini, S., Hou, R., Inan, H., Kardas, M., Kerkez, V., Khabsa, M., Kloumann, I., Korenev, A., Koura, P.~S., Lachaux, M.-A., Lavril, T., Lee, J., Liskovich, D., Lu, Y., Mao, Y., Martinet, X., Mihaylov, T., Mishra, P., Molybog, I., Nie, Y., Poulton, A., Reizenstein, J., Rungta, R., Saladi, K., Schelten, A., Silva, R., Smith, E.~M., Subramanian, R., Tan, X.~E., Tang, B., Taylor, R., Williams, A., Kuan, J.~X., Xu, P., Yan, Z., Zarov, I., Zhang, Y., Fan, A., Kambadur, M., Narang, S., Rodriguez, A., Stojnic, R., Edunov, S., and Scialom, T.
\newblock Llama 2: Open foundation and fine-tuned chat models, 2023.
\newblock URL \url{https://arxiv.org/abs/2307.09288}.

\bibitem[Wang et~al.(2021)Wang, Agarwal, and Papailiopoulos]{wang2021pufferfish}
Wang, H., Agarwal, S., and Papailiopoulos, D.
\newblock Pufferfish: Communication-efficient models at no extra cost.
\newblock In Smola, A., Dimakis, A., and Stoica, I. (eds.), \emph{Proceedings of Machine Learning and Systems}, volume~3, pp.\  365--386, 2021.
\newblock URL \url{https://proceedings.mlsys.org/paper_files/paper/2021/file/94cb28874a503f34b3c4a41bddcea2bd-Paper.pdf}.

\bibitem[Wei et~al.(2024)Wei, Moalla, Pascanu, and Gulcehre]{wei2024building}
Wei, X., Moalla, S., Pascanu, R., and Gulcehre, C.
\newblock Building on efficient foundations: Effective training of {LLMs} with structured feedforward layers.
\newblock In Globerson, A., Mackey, L., Belgrave, D., Fan, A., Paquet, U., Tomczak, J., and Zhang, C. (eds.), \emph{Advances in Neural Information Processing Systems}, volume~37, pp.\  4689--4717. Curran Associates, Inc., 2024.
\newblock \doi{10.52202/079017-0153}.

\bibitem[Wortsman et~al.(2024)Wortsman, Liu, Xiao, Everett, Alemi, Adlam, Co-Reyes, Gur, Kumar, Novak, Pennington, Sohl-Dickstein, Xu, Lee, Gilmer, and Kornblith]{wortsman2024smallscale}
Wortsman, M., Liu, P.~J., Xiao, L., Everett, K.~E., Alemi, A.~A., Adlam, B., Co-Reyes, J.~D., Gur, I., Kumar, A., Novak, R., Pennington, J., Sohl-Dickstein, J., Xu, K., Lee, J., Gilmer, J., and Kornblith, S.
\newblock Small-scale proxies for large-scale transformer training instabilities.
\newblock In \emph{The Twelfth International Conference on Learning Representations}, 2024.
\newblock URL \url{https://openreview.net/forum?id=d8w0pmvXbZ}.

\bibitem[Yang et~al.(2025)]{yang2025qwen3technicalreport}
Yang, A. et~al.
\newblock Qwen3 technical report, 2025.
\newblock URL \url{https://arxiv.org/abs/2505.09388}.

\bibitem[Zarka et~al.(2026)Zarka, Ahmed, Belilovsky, and Oyallon]{zarka2026breaking}
Zarka, J., Ahmed, D., Belilovsky, E., and Oyallon, E.
\newblock Breaking routing and inter-device dependencies in mixture-of-experts, 2026.
\newblock URL \url{https://hal.science/hal-05878234}.

\end{thebibliography}

\clearpage
\appendix

\section{Experimental Details}
\label{app:experimental-details}

\subsection{Architectures and Initialization}
\label{app:architectures}

Our models preserve selected proportions of Qwen3-MoE rather than uniformly scaling a released checkpoint. We keep head dimension $d_h=128$, total query width $h_qd_h=2d$, and expert intermediate width $m=3d/8$. Depth and model width are chosen to reach the target active parameter scales while retaining these proportions. LatentMoE uses the same backbone dimensions with latent width $\ell=d/4$.

Table~\ref{tab:model-configs} gives the backbone configurations, where $L$ is the number of Transformer layers, $d$ the model width, $h_q$ and $h_{\mathrm{kv}}$ the numbers of query and key--value heads, $m$ the expert intermediate width, and $\ell$ the latent width.

\begin{table}[!ht]
    \centering
    \small
    \caption{\textbf{Backbone configurations.}
    The latent width $\ell$ applies only to LatentMoE. At all three scales,
    the full-rank MoE uses $64$ experts with top-$8$ routing, while
    LatentMoE uses $256$ experts with top-$32$ routing.}
    \label{tab:model-configs}
    \resizebox{\columnwidth}{!}{%
        \begin{tabular}{lrrrrrrr}
            \toprule
            Reference & $L$ & $d$ & $h_q$ & $h_{\mathrm{kv}}$
            & $d_h$ & $m$ & $\ell$ \\
            \midrule
            \smallscale & 14 & 576  & 9  & 1 & 128 & 216 & 144 \\
            \midscale & 22 & 896 & 14 & 2 & 128 & 336 & 224 \\
            \largescale & 24 & 1152 & 18 & 2 & 128 & 432 & 288 \\
            \bottomrule
        \end{tabular}
    }
\end{table}

The backbone uses pre-RMSNorm, QK normalization, SwiGLU, and RoPE~\citep{su2024roformer} with base $10^6$. There are no shared experts, and the input embedding and language-model head are untied. Routing scores are computed from the original hidden state using a softmax over all experts, with the selected probabilities renormalized to sum to one.

We follow the TorchTitan Qwen3-MoE initialization. Most embeddings and linear weights are initialized from $\mathcal{N}(0,0.02^2)$. Projections that write directly to the residual stream use standard deviation $0.02/\sqrt{2L}$. In LatentMoE, this scaling is applied at the shared up-projection, while the shared down-projection and latent expert matrices use standard deviation $0.02$. Normalization weights are initialized to one.

\FloatBarrier

\subsection{Optimization Details}
\label{app:optimization}

Our optimization setup broadly follows prior work~\citep{ahmed2026know,janson2026spectron}, with adaptations for MoE architectures. Muon uses momentum $0.95$, Nesterov momentum, and five Newton--Schulz iterations while AdamW uses $(\beta_1,\beta_2)=(0.9,0.95)$. Normalization parameters are excluded from weight decay, and the global gradient norm is clipped to $1.0$.

Spectron uses the same momentum and Newton--Schulz settings as Muon, with one FP32 power iteration per factor for spectral-norm estimation.

Peak learning rates are searched on a $\{1,5,7\}\times10^j$ grid. At \smallscale{}, we tune weight decay over $\{0.1,0.01,0.001\}$ and find $0.1$ to perform best across all settings. We carry this value to \midscale{} and \largescale{}; it also matches Kimi K3 pretraining~\citep{kimi2026k3}.

\paragraph{Implementation details.} All runs use \texttt{torch.compile} and seed $1000$.

For the Kimi K3 architectural comparison, SiTU-GLU uses gate and up-projection softcaps of $4$ and $25$, respectively. The added RMSNorm uses the Qwen3 baseline epsilon of $10^{-6}$.

Load balancing uses TorchTitan's expert-bias update with coefficient $10^{-3}$. No differentiable load-balancing loss is used, and tokens are not dropped.

\subsection{Compute Accounting}
\label{app:compute}

Let $\mathcal{F}$ denote forward matrix multiplication FLOPs per token, $S$ the sequence length, and $V=32{,}000$ the vocabulary size. A multiply--accumulate counts as two FLOPs. The attention cost for one layer is
\begin{equation}
    \mathcal{F}_{\mathrm{attn}}
    =
    4dd_h(h_q+h_{\mathrm{kv}})
    +2(S+1)h_qd_h.
    \label{eq:attention-forward-flops}
\end{equation}

Let $E_{\mathrm{MoE}}$ and $E_{\mathrm{Latent}}$ denote the total expert counts, and $K_{\mathrm{MoE}}$ and $K_{\mathrm{Latent}}$ the numbers selected per token. We use $(E_{\mathrm{MoE}},K_{\mathrm{MoE}})=(64,8)$ and $(E_{\mathrm{Latent}},K_{\mathrm{Latent}})=(256,32)$ throughout. The corresponding model costs are
\begin{equation}
\begin{aligned}
    &\mathcal{F}_{\mathrm{MoE}}={}\\
    &L\Bigl[\mathcal{F}_{\mathrm{attn}}+2dE_{\mathrm{MoE}}
        +6K_{\mathrm{MoE}}dm\Bigr]+2dV.
\end{aligned}
\label{eq:moe-forward-flops}
\end{equation}
\begin{equation}
\begin{aligned}
    &\mathcal{F}_{\mathrm{LatentMoE}}={}\\
    &L\Bigl[\mathcal{F}_{\mathrm{attn}}+2dE_{\mathrm{Latent}}
        +4d\ell+6K_{\mathrm{Latent}}\ell m\Bigr]+2dV.
\end{aligned}
\label{eq:latentmoe-forward-flops}
\end{equation}
The router terms count logits for all experts, the terms with coefficient $6$ count the three selected expert projections, $4d\ell$ counts the shared latent projections, and $2dV$ counts the language-model head. We omit elementwise operations, normalization, RoPE, optimizer updates, communication, and embedding lookups for all models.

Because $\ell=d/4$ and $K_{\mathrm{Latent}}=4K_{\mathrm{MoE}}$, the selected-expert terms in Eqs.~\eqref{eq:moe-forward-flops} and \eqref{eq:latentmoe-forward-flops} are equal. Relative to the full-rank MoE, the LatentMoE configuration therefore adds the cost of the shared projections and a four-times-larger router. Substitution gives $228.88$M and $236.63$M forward FLOPs per token at the \smallscale{} reference, $700.82$M and $726.05$M at the \midscale{} reference, and $1160.29$M and $1202.76$M at the \largescale{} reference, for the full-rank MoE and LatentMoE respectively.

\paragraph{Reference horizons.} We determine the full-rank training horizons using the Joint MoE scaling laws~\citep{ludziejewski2025joint}. The fit has the form
\begin{equation}
    \mathcal{L}_{\mathrm{fit}}(N,D)
    =
    a_NN^\mu+a_DD^\nu+c,
\end{equation}
where $N$ is the number of active matrix parameters, $D$ is the number of training tokens, and $c$ is an additive constant. Since $c$ does not affect the stationary allocation, we use
\begin{equation}
\begin{aligned}
    a_N&=21.8330, & \mu&=-0.1676,\\
    a_D&=119.9126, & \nu&=-0.2338.
\end{aligned}
\end{equation}
Under the training-compute proxy $C\approx6ND$, the stationary allocation satisfies
\begin{equation}
    a_N\mu N^\mu=a_D\nu D^\nu,
\end{equation}
giving
\begin{equation}
    D_{\mathrm{ref}}(N)
    =
    \left(
        \frac{a_N\mu}{a_D\nu}N^\mu
    \right)^{1/\nu}.
    \label{eq:joint-moe-token-budget}
\end{equation}
The cited fit uses a different routing configuration, so we use this extrapolation to define a reproducible training budget rather than to claim that our configurations are globally compute-optimal.

We approximate total training compute by
\begin{equation}
    C=3D\mathcal{F},
\end{equation}
excluding the minor optimizer overhead. After rounding the full-rank horizon to complete global batches, the LatentMoE horizon is chosen to match its training FLOPs:
\begin{equation}
    T_{\mathrm{LatentMoE}}
    =
    \left\lceil
        T_{\mathrm{MoE}}
        \frac{\mathcal{F}_{\mathrm{MoE}}}
             {\mathcal{F}_{\mathrm{LatentMoE}}}
    \right\rceil.
\end{equation}
Here, $T$ denotes the number of optimization steps.
The resulting parameter counts and token horizons are reported in Table~\ref{tab:experiment-summary}.

\subsection{IsoFLOP Validation of the \smallscale{} Reference}
\label{app:isoflop}

Table~\ref{tab:isoflop-100m} reports a local IsoFLOP validation around the \smallscale{} reference, comparing $75$M, $100$M, and $125$M full-rank MoE configurations under matched training FLOPs with learning rates tuned independently at each size. All models are evaluated on the FineWeb v1.4.0 validation stream described in Sec.~\ref{sec:experimental-setup}. The $100$M model achieves the lowest validation cross-entropy among the tested configurations. Based on this local validation, we use the same scaling-law prescription at the \midscale{} and \largescale{} scales without additional local IsoFLOP sweeps.

\noindent\begin{minipage}{\columnwidth}
    \centering
    \small
    \setlength{\tabcolsep}{4pt}
    \captionof{table}{\textbf{Local IsoFLOP validation of the \smallscale{} reference on
    FineWeb v1.4.0.} The best learning rate at each model size is shown.}
    \label{tab:isoflop-100m}
    \begin{tabular}{lcrrr}
        \toprule
        Active & $(L,d,m)$ & LR & CE $\downarrow$ & PPL $\downarrow$ \\
        \midrule
        $75$M
        & $(12,512,192)$
        & $1\times10^{-2}$ & 2.7524 & 15.68 \\
        $100$M
        & $(14,576,216)$
        & $7\times10^{-3}$ & \textbf{2.7414} & \textbf{15.51} \\
        $125$M
        & $(15,640,240)$
        & $5\times10^{-3}$ & 2.7594 & 15.79 \\
            \bottomrule
        \end{tabular}
\end{minipage}

\end{document}